\documentclass[lettersize,journal]{IEEEtran}

\usepackage{amsmath,amsfonts}
\usepackage{amssymb}
\usepackage{algorithmic}
\usepackage{algorithm}
\usepackage{array}
\usepackage[caption=false,font=normalsize,labelfont=sf,textfont=sf]{subfig}
\usepackage{textcomp}
\usepackage{stfloats}
\usepackage{url}
\usepackage{xurl}
\usepackage{verbatim}
\usepackage{graphicx}
\usepackage{cite}
\usepackage{placeins}
\usepackage{booktabs}
\usepackage{multirow}
\usepackage[table]{xcolor}
\usepackage[normalem]{ulem}
\usepackage{comment}
\usepackage{tikz}
\usetikzlibrary{arrows.meta}

\usepackage[T1]{fontenc}
\usepackage[most]{tcolorbox}
\usepackage[hidelinks]{hyperref}

\newtcolorbox{paperprompt}[1]{enhanced,breakable,colback=black!2,colframe=black!70,colbacktitle=black!70,coltitle=white,colupper=black,fonttitle=\small\bfseries,fontupper=\small,title={#1},title after break={#1 (continued)},boxrule=0.5pt,arc=1mm}

\newcommand{\promptgap}[1][\smallskipamount]{\par\addvspace{#1}}
\newcommand{\paperfield}[1]{
  \par\smallskip\textbf{\#\#\# #1}\par
}

\newcommand{\murprompttextcolor}{black}
\newtcolorbox{murprompt}[2][]{
  enhanced,
  breakable,
  lines before break=5,
  width=\linewidth,
  colback=black!3,
  colframe=black!72,
  colbacktitle=black!72,
  coltitle=white,
  colupper=\murprompttextcolor,
  fonttitle=\small\bfseries,
  fontupper=\small,
  title={#2},
  title after break={#2 (continued)},
  boxrule=0.6pt,
  arc=1mm,
  left=2mm,
  right=2mm,
  top=1.5mm,
  bottom=1.5mm,
  before skip=6pt,
  after skip=6pt,
  before upper={\setlength{\parindent}{0pt}\raggedright\setlength{\emergencystretch}{1em}},
  #1
}

\begin{document}

\title{Mu$\mathrm{R}^{2}$: Mutually Guided Retrieval and Reasoning in GraphRAG for Knowledge Graph Question Answering}

\author{
\begin{minipage}[t]{0.32\textwidth}
\centering
{\large Qian Guo}\\[3pt]
{\small Guangzhou University,\\ Guangzhou, China}\\[2pt]
{\small\textcolor{blue}{\texttt{2112406180@e.gzhu.edu.cn}}}
\end{minipage}\hfill
\begin{minipage}[t]{0.32\textwidth}
\centering
{\large Yajing Wu}\\[3pt]
{\small Chinese Academy of Sciences, China\\ Guangzhou University, Guangzhou, China}\\[2pt]
{\small\textcolor{blue}{\texttt{yajing.wu@ia.ac.cn}}}
\end{minipage}\hfill
\begin{minipage}[t]{0.32\textwidth}
\centering
{\large Yongqiang Tang}\\[3pt]
{\small Chinese Academy of Sciences, China\\ Guangzhou University, Guangzhou, China}\\[2pt]
{\small\textcolor{blue}{\texttt{yongqiang.tang@ia.ac.cn}}}
\end{minipage}
\par\vspace{12pt}
\makebox[\textwidth][c]{%
\begin{minipage}[t]{0.40\textwidth}
\centering
{\large Wensheng Zhang}\\[3pt]
{\small Guangzhou University,\\ Guangzhou, China}\\[2pt]
{\small\textcolor{blue}{\texttt{zhangwenshengia@hotmail.com}}}
\end{minipage}}
\thanks{This work was supported in part by the New Generation Artificial Intelligence-National Science and Technology Major Project (2025ZD0123401) of China, and in part by the National Natural Science Foundation of China (62476274, U22B2048, 62622603), in part by the Special Project of Joint Funding for Municipal, University (Institute) and Enterprise under the Guangzhou Basic Research Program (2024A03J0395),  in part by the Science and Technology Projects in Guangzhou (2024D03J0010).(\textit{Qian Guo and Yajing Wu contributed equally to this work.})
(\textit{Corresponding authors: Yajing Wu and Yongqiang Tang.})}
\IEEEcompsocitemizethanks{
\IEEEcompsocthanksitem Q. Guo and W. Zhang are with Guangzhou University, Guangzhou, 510006, China.
\IEEEcompsocthanksitem Y. Wu and Y. Tang are with the Institute of Automation, Chinese Academy of Sciences, Beijing, 100190, China, and Guangzhou University, Guangzhou, 510006, China.
}

\thanks{}}

\markboth{}
{}


\maketitle

\begin{abstract}
Graph-based Retrieval-Augmented Generation (GraphRAG) supports Knowledge Graph Question Answering (KGQA) by retrieving relational evidence with a Graph Neural Network (GNN)  for Large Language Model (LLM) reasoning. 
However, in most GraphRAG frameworks, retrievers and
LLM reasoners often make key decisions at separate stages, which can leave evidence
selection semantically misaligned with the reasoner's
interpretation of the question.
To this end, we propose Mu$\mathrm{R}^{2}$ (\textbf{Mu}tually Guided \textbf{R}etrieval and \textbf{R}easoning), which uses language semantics to guide GNN retrieval
and retrieved relations to guide LLM question decomposition.
Specifically, to provide feature-level semantic supervision beyond answer-entity labels, Mu$\mathrm{R}^{2}$ aligns projected final states of reachable correct-answer entities with frozen semantic
features during training. 
Further, we combine entity scores with maximum accumulated path relevance in both the intermediate ranking loss and final candidate ranking. 
In turn, Mu$\mathrm{R}^{2}$ constructs reference questions
from retrieved path facts and selects them by question
relevance and candidate rank, helping the LLM formulate
subquestions that correspond to the available graph evidence. Extensive experiments on KGQA benchmarks demonstrate the effectiveness of Mu$\mathrm{R}^{2}$, achieving state-of-the-art performance in both H@1 and F1 among the compared GraphRAG methods under identical settings. 
\end{abstract}


\section{Introduction}

\IEEEPARstart{R}{ecent} advances in Large Language Models (LLMs) have driven progress in knowledge-intensive question answering, yet gaps in their internal knowledge can lead to hallucinated answers~\cite{liu2025dualreasoning,huang2025hallucination}.
Knowledge Graphs (KGs) provide explicit facts about entities and their relations as external evidence for LLM answers~\cite{luo2024rog,mavromatis2025gnnrag}.
In Knowledge Graph Question Answering (KGQA), Retrieval-Augmented Generation (RAG) methods retrieve question-relevant facts from the KG to support LLM answer generation~\cite{lewis2020rag,mavromatis2025gnnrag}. 
Graph-based RAG (GraphRAG) further exploits the graph's relational structure to retrieve and organize this evidence~\cite{peng2024graphrag}.
This ability to connect evidence across relations makes GraphRAG well suited to complex KGQA involving multi-hop reasoning~\cite{li2025subgraphrag}.

\begin{figure}[!t]
    \centering
    \includegraphics[width=\columnwidth]{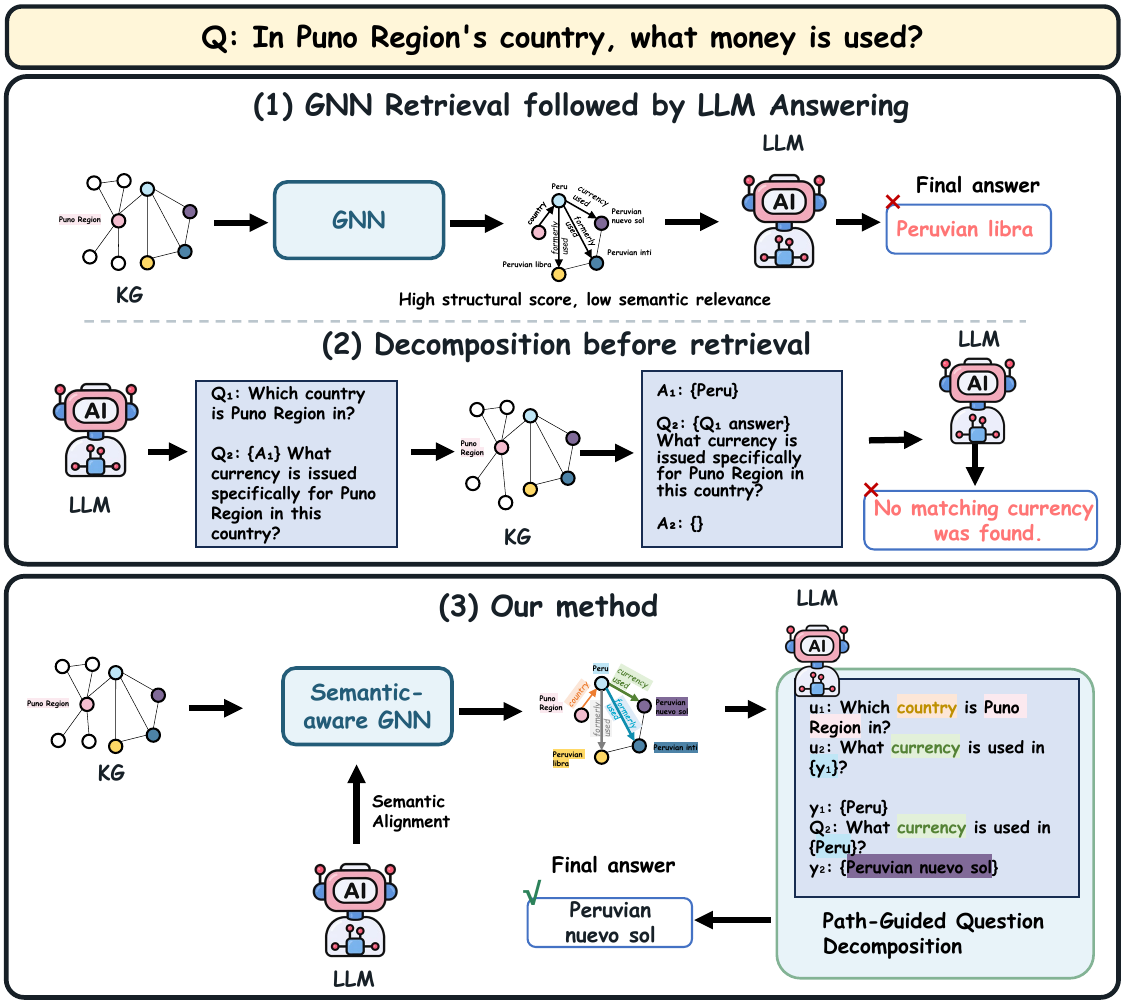}
     \caption{Illustrative comparison of retrieval and reasoning designs for KGQA. (1) GNN retrieval followed by LLM answering: the GNN prioritizes a candidate supported by a structurally valid but question-mismatched path through “formerly used,” and the LLM subsequently returns the former currency Peruvian libra. (2) Decomposition before retrieval may introduce a region-specific issuance constraint absent from the question, leaving the second subquestion unanswered. (3) Mu$\mathrm{R}^{2}$ introduces mutual guidance: language semantics guides GNN retrieval, while retrieved relations guide LLM question decomposition along the intended country-to-currency chain, yielding Peruvian nuevo sol.}
     \label{fig:motivation}
\end{figure}

Within this GraphRAG paradigm, KGQA systems coordinate two functional roles: a \textit{retriever} selects question-relevant graph evidence, and a \textit{reasoner} uses that evidence to derive the answer~\cite{park2026prograg,luo2024rog}.
Fig.~\ref{fig:motivation}(1) illustrates one representative design,  in which a Graph Neural Network (GNN) retrieves graph evidence and an LLM reasons over it, exemplified by GNN-RAG~\cite{mavromatis2025gnnrag} and DualR~\cite{liu2025dualreasoning}.
By delegating graph exploration to the GNN, this design reduces the need for repeated LLM calls during retrieval while retaining the LLM's ability to compare and interpret the retrieved paths~\cite{mavromatis2025gnnrag,liu2025dualreasoning}.
Yet structural validity alone does not ensure that highly ranked evidence matches the relations required by the question ~\cite{park2026prograg,luo2025graphconstrained}. As illustrated in Fig. 1(1), a retriever may rank “Peruvian libra,” reached through “formerly used,” above “Peruvian nuevo sol,” reached through “currency used,” although the question asks which currency is used in Puno Region’s country. 
To make the intermediate reasoning steps explicit before retrieval, an alternative design first decomposes the question and then retrieves evidence for the resulting subquestions. This decomposition focuses retrieval on simpler subquestions. ProgRAG~\cite{park2026prograg} and KELDaR~\cite{li-etal-2024-framework} exemplify this decomposition-first design, as illustrated in Fig.~\ref{fig:motivation}(2).
However, if an early subquestion commits to an unsupported relation interpretation, subsequent retrieval can be restricted to the resulting search direction. In Fig.~\ref{fig:motivation}(2), the second subquestion asks for a currency ``issued specifically for Puno Region,'' adding a restriction absent from the original question. Although their execution orders differ, both designs rely on decisions made in one stage to organize the next.

Overall, making these decisions within separate stages can leave evidence selection and question interpretation insufficiently coordinated~\cite{um2026rporag}.
Existing frameworks already connect GNN retrieval and LLM reasoning through semantic representations and graph paths~\cite{liu2025dualreasoning,liu2025ggr,mavromatis2025gnnrag}. In DualR~\cite{liu2025dualreasoning}, for example, the LLM encodes the question and KG relations to guide GNN propagation. \textit{On the one hand,}
the GNN transforms and aggregates these semantic features to score candidate entities.
Answer-entity labels indicate which candidates should score highly, but do not specify which 
semantics the resulting features should preserve. \textit{On the other hand,} whether a path supports an answer depends on how its successive relations connect the topic entity to the candidate under the constraints of the question.
During propagation, the GNN uses local edge relevance to weight individual messages, but predicting answers from the aggregated entity features leaves the cumulative relevance of those edges implicit in answer supervision.
This motivates accounting for the relevance of successive
edges along a path when supervising intermediate answer
predictions.

GNN-retrieved paths also support LLM reasoning by providing
evidence for evaluating candidate
answers~\cite{liu2025dualreasoning,mavromatis2025gnnrag}.
These relations can also inform an earlier decision: which
intermediate entities and relations to ask about when decomposing
the question. When decomposition precedes retrieval, the LLM must infer any
unstated intermediate relations without graph evidence and may
introduce constraints absent from the original question~\cite{park2026prograg,li-etal-2024-framework}.
Drawing on relations in retrieved paths can therefore help ground subquestion formulation in graph evidence, reducing the risk of hallucinations arising from reliance on the LLM’s internal knowledge.

To this end, we propose Mu$\mathrm{R}^{2}$ (\textbf{Mu}tually guided \textbf{R}etrieval and \textbf{R}easoning) for  KGQA, which uses language semantics to guide GNN retrieval and retrieved relations to guide LLM question decomposition,  as illustrated in Fig.~\ref{fig:motivation}(3).  Specifically, the retriever uses LLM-derived
semantic features of questions and KG relations for graph propagation. During retriever training, we further align projected final GNN features of reachable correct answer entities with frozen LLM-derived semantic features, providing feature-level supervision beyond answer labels.
We also incorporate the maximum accumulated edge relevance
over retained paths to each candidate into intermediate
training supervision and final candidate ranking, allowing answer labels to guide
edge-relevance scores more directly. In turn, relation-specific templates convert retrieved path
facts into reference questions, which are selected by
question relevance and candidate rank.
These reference questions provide relation and entity cues before
subquestions are generated, helping the LLM formulate
reasoning steps that correspond to the available graph evidence. 
Our main contributions are summarized as follows:
\begin{itemize}
\item We propose Mu$\mathrm{R}^{2}$, a framework for KGQA that coordinates GNN retrieval and LLM reasoning through mutual guidance. Language semantics guides graph representation learning and evidence selection, while retrieved relations guide LLM question decomposition.

   \item We strengthen retriever training through
    answer-conditioned semantic feature alignment and
    intermediate supervision incorporating accumulated
    path relevance. The former aligns projected answer-entity features with frozen
question--answer semantic features, while the latter combines
entity-feature scores with accumulated path relevance
to compute the intermediate ranking loss.

    \item We construct reference questions from GNN-retrieved paths and select them using question relevance and candidate rank. This makes retrieved relations available to guide LLM question decomposition before intermediate reasoning steps are formed.

    \item  We conduct extensive experiments on KGQA benchmarks. The results demonstrate the effectiveness of Mu$\mathrm{R}^{2}$ in improving KGQA performance through mutual guidance between GNN retrieval and LLM reasoning.
\end{itemize}

The remainder of this paper is organized as follows. 
Section~\ref{sec:related_work} reviews related work on KGQA. Section~\ref{sec:approach} formulates the KGQA task and
presents Mu$\mathrm{R}^{2}$, covering language-guided GNN
retrieval and retrieval-guided decomposition and answering.
Section~\ref{sec:experiments} presents the experimental
results and analysis.
Section~\ref{sec:conclusion} concludes the paper.

\section{Related Work}
\label{sec:related_work}

We review three lines of research
to clarify the connections between retrieval and reasoning.
We first examine evidence retrieval and reasoning over
relational structures, covering both evidence acquisition
and multi-hop inference. We then discuss the alignment of
structural and linguistic representations and the integration
of semantic information into representation learning and
retrieval. Finally, we consider question decomposition,
focusing on how complex information needs are organized into
intermediate reasoning steps grounded in relational evidence. 
\subsection{Graph-Based Evidence Retrieval and Reasoning} 
Graph-based KGQA focuses on acquiring question-relevant evidence and reasoning over its relational structure. Early work explored evidence construction. For example, GraftNet~\cite{sun2018graftnet} integrates KG facts and textual evidence into question-specific subgraphs. Beyond evidence acquisition, NSM~\cite{he2021nsm} learns intermediate supervision signals to guide multi-hop reasoning. In multi-hop KG link prediction, JMLP~\cite{liu2025jmlp} encodes historical path context and uses separate relation and entity graph self-attention networks to favor interpretable paths over spurious ones. More recent approaches expose graph evidence as explicit paths to support LLM reasoning~\cite{sun2024thinkongraph,luo2024rog,mavromatis2025gnnrag}. Specifically, Think-on-Graph~\cite{sun2024thinkongraph} iteratively selects relations and entities, interleaving graph exploration with LLM reasoning. In contrast, GNN-RAG~\cite{mavromatis2025gnnrag} uses a GNN to predict candidate answer entities, extracts the shortest paths connecting question entities to these candidates, and provides the verbalized paths to an LLM. 
Together, these approaches acquire and organize answer-relevant graph evidence into explicit relational sequences that support downstream reasoning. However, relying primarily on structural graph traversal or post-retrieval path selection cannot recover answer-relevant paths missed during expansion, nor prevent structurally valid but semantically mismatched relations from dominating retrieval. Selecting accurate relational evidence in KGQA therefore requires incorporating the question's language semantics directly into graph representation learning and path selection during retrieval.

\subsection{Graph-Language Alignment and Semantic Integration}

To address this challenge, graph--language research seeks to establish correspondences between graph structure and language semantics. Rather than relying solely on verbalized paths, related approaches learn mappings between structural and linguistic representations or incorporate language semantics into graph representation learning~\cite{tang2024graphgpt,chen2024llaga,wang2024hcp,liu2025dualreasoning}. For example, GraphGPT~\cite{tang2024graphgpt} combines text--graph grounding with instruction tuning to connect graph structure with language. Similarly, LLaGA~\cite{chen2024llaga} organizes graph nodes into structure-aware sequences and projects their representations into the LLM's token embedding space. In text-based RAG, ConRAG~\cite{ye2026conrag} trains a lightweight connector between a frozen retriever and LLM with document-relevance and language-modeling losses to prepend projected retriever features to document token embeddings. In commonsense QA, HCP~\cite{wang2024hcp} uses lexical resources to filter nested entities and attach dictionary paraphrase descriptions to key entity nodes, while applying visibility masks during language-model encoding to fuse QA context into the resulting heterogeneous graph. This design effectively prunes noisy paths and strengthens semantic understanding of graph nodes. In KGQA, DualR~\cite{liu2025dualreasoning} uses a frozen LLM to encode questions and KG relations, and projects these encodings into the GNN's representation space.  These studies show that representation mapping and semantic enrichment effectively align graph structure with language during encoding and retrieval, yet downstream LLMs may still struggle to interpret multi-hop relations along the retrieved paths. Closer graph--language integration therefore requires not only injecting language semantics into retrieval, but also guiding LLMs to organize the structural relationships in retrieved evidence.

\subsection{Question Decomposition for Graph-Grounded Reasoning}

To connect LLM reasoning more closely with graph structure, question decomposition can organize complex questions into intermediate information needs grounded in relational evidence~\cite{fang-etal-2024-dara,park2026prograg}. For example, DARA~\cite{fang-etal-2024-dara} iteratively decomposes a question into subtasks, selects relevant KG relations and classes, and incrementally constructs executable logical forms. This grounds the LLM's intermediate reasoning in concrete operations over the graph. In the related setting of knowledge editing, IRAKE~\cite{liu2025irake} retrieves relevant edited facts before decomposition and uses their associated questions to guide subquestion generation, reducing the risk of skipping necessary facts. More recently, in document-based multi-hop QA, Huang et al.~\cite{huang2026structuredplanning} generate dependent subquestions and triple templates before retrieval, and then retrieve passages and extract structured triples to filter irrelevant context. In KGQA, ProgRAG~\cite{park2026prograg} associates subquestions with key entities and progressively extends reasoning paths as these subquestions are answered. This stepwise organization can help the LLM interpret structured evidence by making the relations relevant to each subquestion and the connections between successive steps explicit. Taken together, these studies show that question decomposition helps coordinate structured evidence with LLM reasoning, yet decomposing a KGQA question without prior cues from retrieved graph paths risks generating subquestions misaligned with available KG relations. Utilizing retrieved relational paths to guide decomposition upfront can ground intermediate reasoning steps directly in available graph evidence. Motivated by these insights, Mu$\mathrm{R}^{2}$ combines language-guided GNN retrieval with retrieval-guided question decomposition to establish mutual guidance between graph retrieval and LLM reasoning.

\section{Approach}
\label{sec:approach}
\subsection{KGQA Task Formulation}
\label{sec:task_formulation}
We first formalize the KGQA task and introduce the notation and graph retrieval backbone used throughout the paper.
A knowledge graph is represented as $\mathcal G=\{(e_s,r,e_o)\mid e_s,e_o\in\mathcal V,\ r\in\mathcal R\}$, where $\mathcal V$ is the entity set and $\mathcal R$ is the relation set. Each triple $(e_s,r,e_o)$ connects a source entity $e_s$ to a target entity $e_o$ through relation $r$.

Given a natural language question $q$ and a knowledge graph $\mathcal G$, KGQA aims to learn a function $F(q,\mathcal G)$ that predicts the answer entities $a\in\mathcal V$. We use $e_q$ to denote a topic entity mentioned in the question and linked to the KG. For questions with multiple topic entities or answers, $e_q$ and $a$ refer to individual entities of the corresponding type.
\begin{figure*}[!t]
    \centering
    \includegraphics[width=\textwidth,keepaspectratio]{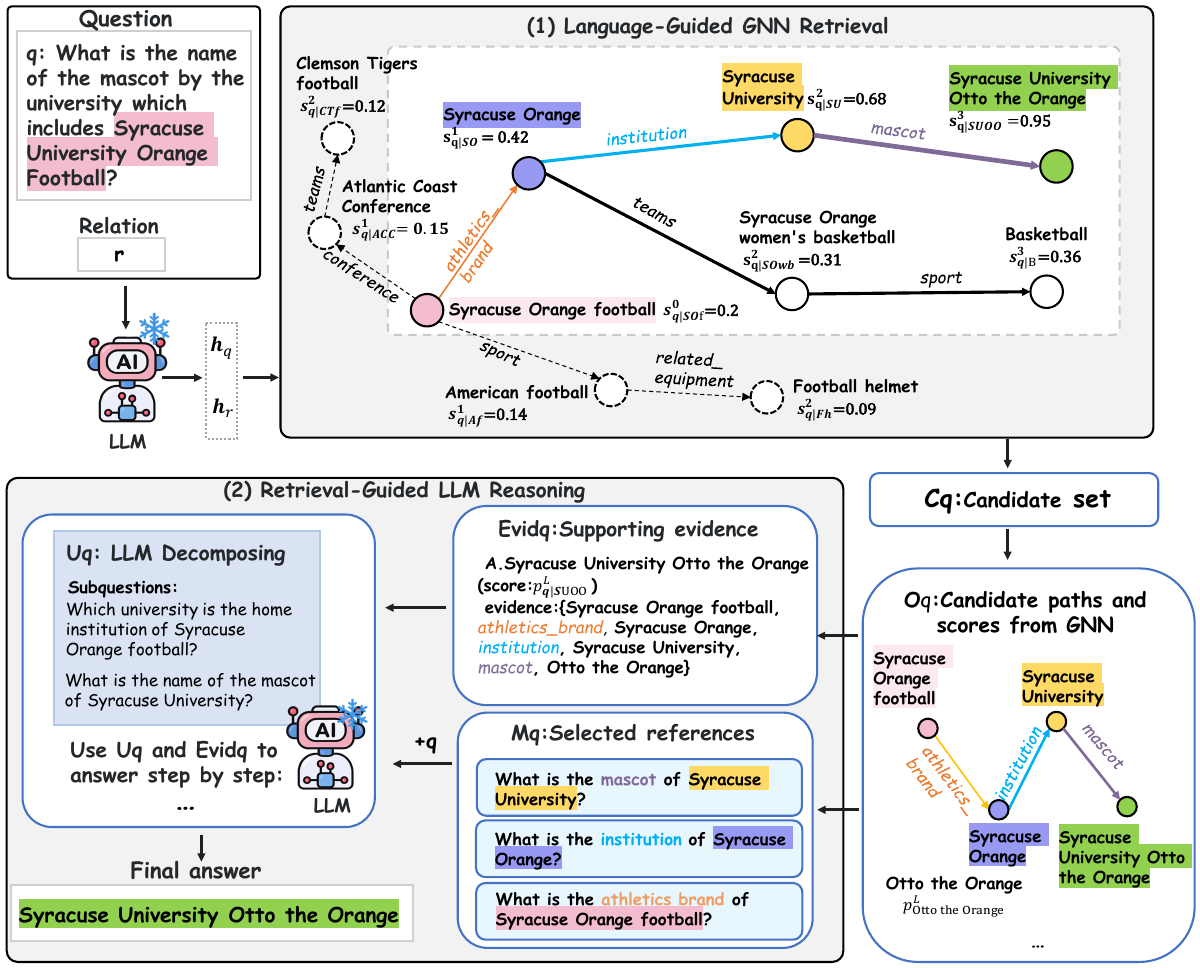}
    \caption{
    Overview of Mu$\mathrm{R}^{2}$. (1) Language-guided GNN retrieval: a frozen LLM encoder extracts question and relation features ($\boldsymbol{h}_q, \boldsymbol{h}_r$) to guide multi-hop graph propagation. At step $\ell$, each entity receives a combined score $s_{q|o}^{\ell}$ (entity subscripts abbreviated, e.g., $\mathrm{SO}$ for \textit{Syracuse Orange}), and candidates in $\mathcal{C}_q$ are ranked by normalized final probabilities $p_{q|o}^{L}$ to form $\mathcal{O}_q$. (2) Retrieval-guided LLM reasoning: relation templates convert retrieved path facts into selected reference questions $\mathcal{M}_q$ to guide the generation of ordered subquestions $\mathcal{U}_q$. The LLM answers these subquestions sequentially using the supporting evidence $\mathrm{Evid}_q$ and previous question--answer pairs to produce the final answer. Snowflakes indicate LLM parameters kept fixed during the depicted stage.
    }
    \label{fig:figure2}
\end{figure*}

\subsection{Language-Guided GNN Retrieval}
\label{sec:gnn_retriever}
Mu$\mathrm{R}^{2}$ enhances GNN retrieval through
accumulated path relevance and answer-conditioned feature
alignment. The former incorporates accumulated path relevance into
intermediate candidate scores, allowing ranking supervision
to account for both entity features and the relevance of
the retained paths reaching each candidate. The latter aligns projected GNN features of reachable
correct-answer entities with frozen LLM-derived semantic
features. In the following, we first describe the backbone's graph expansion and message propagation,
then introduce path relevance accumulation, feature
alignment, and the overall training objective.

\subsubsection{GNN Retrieval Backbone}
\label{sec:graph_retrieval_preliminaries}
The retrieval backbone identifies candidate answer entities
through question-conditioned message propagation over
the KG~\cite{mavromatis2022rearev,mavromatis2025gnnrag}.
Starting from the topic entity $e_q$, the retriever performs
$L$ propagation steps, with $\mathcal C_q^0=\{e_q\}$.
At step $\ell$, the retriever expands the neighbors of
each source entity in $\mathcal C_q^{\ell-1}$ and retains
up to $K$ outgoing edges with the highest relevance scores,
together with its self-loop.
The target entities of the retained edges form
$\mathcal C_q^\ell$.
We define the final candidate set as
\begin{equation}
\mathcal C_q
=
\mathcal C_q^0
\cup\cdots\cup
\mathcal C_q^L.
\end{equation}

To determine which outgoing edges to retain, we compute
their relevance from the source entity features and
the semantic features of the question and relations. Following DualR~\cite{liu2025dualreasoning},
a frozen LLM encoder extracts these semantic features
from the question text and KG relation labels.
A shared trainable two-layer projector maps them into
the $d$-dimensional GNN hidden space, yielding
$\boldsymbol h_q$ and $\boldsymbol h_r$.
The topic entity is initialized with
$\boldsymbol h_{e_q}^{0}=\boldsymbol h_q$. At step $\ell$, the retriever computes an edge relevance
score $\alpha_{q|sr}^{\ell}$ for each outgoing edge
$(e_s,r,e_o)$ with $e_s\in\mathcal C_q^{\ell-1}$,
using the source entity state $\boldsymbol h_s^{\ell-1}$
and the question and relation features:
\begin{equation}
\alpha_{q|sr}^{\ell}=\sigma\Bigl(\boldsymbol W_s^\ell\boldsymbol h_s^{\ell-1}+\boldsymbol W_r^\ell\boldsymbol h_r+\boldsymbol W_q^\ell\boldsymbol h_q+\boldsymbol W_{qr}^\ell(\boldsymbol h_r\odot\boldsymbol h_q)\Bigr),
\label{eq:edge_relevance}
\end{equation}
where
$\boldsymbol W_s^\ell,\boldsymbol W_r^\ell,
\boldsymbol W_q^\ell,\boldsymbol W_{qr}^\ell
\in\mathbb R^{1\times d}$
are trainable weight matrices at step $\ell$,
$\sigma$ denotes the sigmoid function, and $\odot$
denotes elementwise multiplication.
Applying the pruning rule described above to these
scores yields the retained edge set $\mathcal N_q^\ell$,
whose target entities form $\mathcal C_q^\ell$.
Each target entity $e_o\in\mathcal C_q^\ell$ updates
its features by aggregating messages over retained
incoming edges, weighted by their relevance scores:
\begin{equation}
\boldsymbol h_o^\ell
=\delta\Bigl(
\sum\nolimits_{(e_s,r,e_o)\in   \mathcal N_q^\ell}
\alpha_{q|sr}^{\ell}\boldsymbol W^\ell
(\boldsymbol h_s^{\ell-1}\odot\boldsymbol h_r)
\Bigr),
\label{eq:entity_update}
\end{equation}
where $\boldsymbol W^\ell\in\mathbb R^{d\times d}$ is a trainable transformation matrix at step $\ell$ and $\delta$ denotes the activation function. Each incoming message combines the source entity state with relation features, and its contribution is weighted by $\alpha_{q|sr}^{\ell}$. For $\ell<L$, the updated entity features are used to
score outgoing edges at the next propagation step.

\begin{figure}[!t]
    \centering
    \includegraphics[width=\columnwidth]{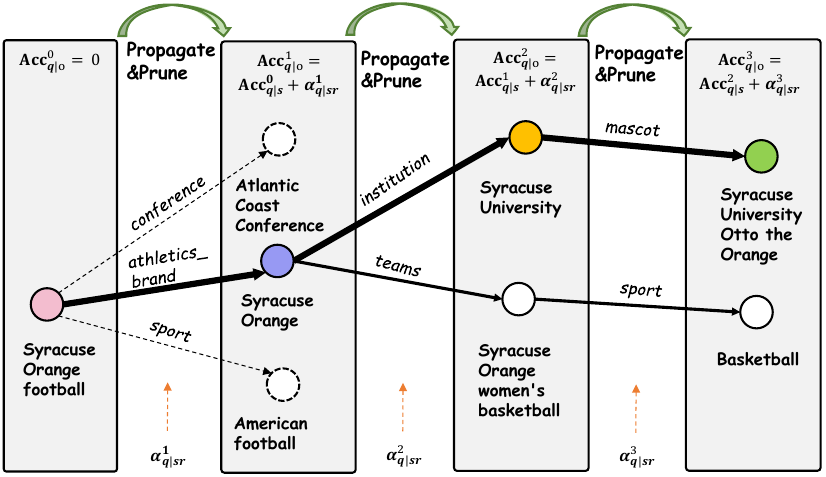}
    \caption{Illustration of path-enhanced GNN retrieval over three steps ($\ell=1,2,3$). Starting from the topic entity \textit{Syracuse Orange football} ($\mathrm{Acc}_{q|o}^{0}=0$), the retriever alternates between message propagation and top-$K$ edge pruning, recursively accumulating edge relevance scores $\alpha_{q|sr}^\ell$ along retained relation paths to inform candidate ranking.}
    \label{fig:path-enhance}
\end{figure}

\subsubsection{Path-Enhanced GNN Retrieval}
The backbone uses the edge relevance scores in Eq.~\eqref{eq:edge_relevance} for pruning and message
weighting.
We further accumulate these scores along retained paths
and incorporate the result into intermediate candidate
predictions.
This allows candidate supervision to account explicitly
for the relevance accumulated from the topic entity,
alongside the entity features obtained through message
aggregation.

For each topic entity $e_s\in\mathcal C_q^0$, we initialize
$\mathrm{Acc}_{q|s}^{0}=0$.
At propagation step $\ell$, the accumulated path relevance
of each retained target entity $e_o$ is
\begin{equation}
\mathrm{Acc}_{q|o}^\ell
=
\max_{(e_s,r,e_o)\in\mathcal N_q^\ell}
\left(
\mathrm{Acc}_{q|s}^{\ell-1}
+
\alpha_{q|sr}^{\ell}
\right).
\label{eq:path_s}
\end{equation}
This recurrence assigns $e_o$ the highest accumulated
edge relevance among the retained $\ell$-step traversals
reaching it, including contributions from self-loops.

At steps $1 \le \ell \le L$, we combine this
path relevance with an MLP score computed from the
candidate and question features:
\begin{equation}
s_{q|o}^\ell
=
\mathrm{MLP}\left(
[\boldsymbol h_o^\ell;\boldsymbol h_q]
\right)
+
\lambda_p\mathrm{Acc}_{q|o}^\ell,
\label{eq:path_aware_candidate_score}
\end{equation}
where $\lambda_p\geq0$ controls the contribution of
accumulated path relevance.
We normalize these scores over the retained candidates
to obtain the intermediate answer probabilities:
\begin{equation}
p_{q|o}^\ell
=
\frac{\exp(s_{q|o}^\ell)}
{\displaystyle\sum_{e_i\in\mathcal C_q^\ell}
\exp(s_{q|i}^\ell)},
\qquad e_o\in\mathcal C_q^\ell.
\label{eq:intermediate_candidate_probability}
\end{equation}

We supervise these predictions using annotated answers.
The intermediate ranking loss is
\begin{equation}
\mathcal L_{\mathrm{layer}}
=
-\mathbb E_{\ell,(q,a)}
\left[\log p_{q|a}^{\ell}\right],
\label{eq:intermediate_ranking_loss}
\end{equation}
where the expectation averages uniformly over intermediate
steps $1 \le \ell < L$ with at least one reachable annotated
answer and, within each step, over training pairs $(q,a)$
satisfying $a\in\mathcal C_q^\ell$. 
We set $\mathcal L_{\mathrm{layer}}=0$ if no eligible
pair exists at any intermediate step. The intermediate-layer answer-prediction loss supervises
the probability assigned to each reachable annotated
answer, using candidate scores that combine entity
features with accumulated path relevance.


\subsubsection{Answer-conditioned Semantic Feature Alignment}
Even when a correct answer receives a high predicted
probability, the retrieved evidence may still be
semantically misaligned with the question interpretation
used in downstream LLM reasoning. To guide the learning of entity features used for
candidate selection, we align the projected final features
of reachable correct-answer entities with frozen
LLM-derived semantic features of their corresponding
question-answer pairs.
\begin{figure}[!t]
    \centering
    \includegraphics[width=\columnwidth]{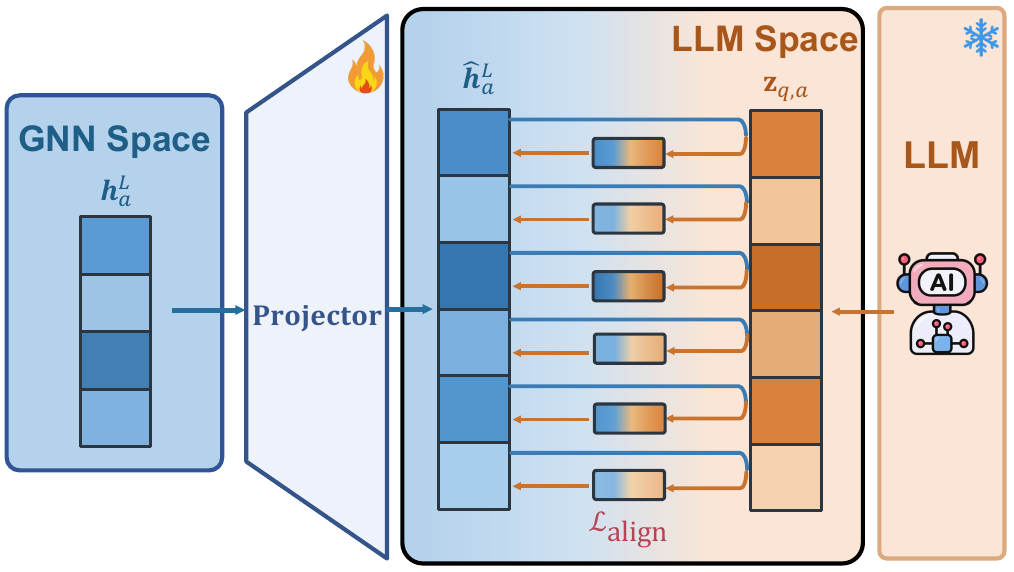}
     \caption{Illustration of answer-conditioned semantic feature alignment. During retriever training, a trainable projector maps the final GNN features $\boldsymbol{h}_a^L$ of each reachable answer entity into the LLM space as $\widehat{\boldsymbol{h}}_a^L$, which is aligned with the frozen question--answer semantic target $\mathbf{z}_{q,a}$ under $\mathcal{L}_{\mathrm{align}}$. The flame and snowflake denote trainable and frozen components, respectively.}
     \label{fig:Feature Alignment}
\end{figure}

For each training question $q$ and its annotated answer
entity $a$, we precompute the semantic target using
the frozen LLM encoder:
\begin{equation}
\mathbf z_{q,a}
=
\mathrm{LLM}\left(q\Vert a\right),
\label{eq:answer_semantic_target}
\end{equation}
where $\Vert$ denotes text concatenation and the answer
entity $a$ is represented by its name or, when its name
is unavailable, its identifier. Conditioning on $q$ allows the same answer entity to
receive different semantic targets across questions.

Let $\boldsymbol h_a^L$ denote the features of answer
entity $a$ after $L$ propagation steps for question $q$.
These GNN features and the semantic target
$\mathbf z_{q,a}$ lie in different feature spaces.
We therefore introduce a lightweight trainable projector
$P:\mathbb R^d\rightarrow\mathbb R^{d_{\mathrm{LLM}}}$
to map the GNN features into the LLM feature space,
yielding
$\widehat{\boldsymbol h}_a^L=P(\boldsymbol h_a^L)$,
where $d_{\mathrm{LLM}}$ is the LLM feature dimension.
We minimize the cosine distance between the projected
features and their semantic targets:
\begin{equation}
\mathcal L_{\mathrm{align}}
=
\mathbb E_{(q,a)}
\left[
1-\cos\left(
\widehat{\boldsymbol h}_a^L,
\mathbf z_{q,a}
\right)
\right],
\label{eq:alignment_loss}
\end{equation}
where the expectation averages uniformly over training
pairs satisfying $a\in\mathcal C_q^L$ for which a
precomputed semantic target is available.
If no eligible pair exists, we set
$\mathcal L_{\mathrm{align}}=0$.

Gradients from this loss propagate through the
computations that produce the final answer features,
updating $P$, the shared input projector, and the GNN
parameters governing edge scoring and message propagation.
This provides a semantic constraint on how features are
transformed and aggregated, complementing answer-entity
supervision.
The LLM encoder and semantic targets remain fixed,
and alignment is applied only during retriever training.

\noindent
\textbf{Training objective.}
For final answer prediction, we use cross-entropy with
label smoothing to compute $\mathcal L_{\mathrm{ans}}$
from the final candidate probabilities and annotated
answers.
We train the retriever by minimizing
\begin{equation}
\mathcal L
=
\mathcal L_{\mathrm{ans}}
+
\alpha_1\mathcal L_{\mathrm{align}}
+
\alpha_2\mathcal L_{\mathrm{layer}},
\label{eq:gnn_objective}
\end{equation}
where $\alpha_1$ and $\alpha_2$ weight the alignment loss
and the intermediate-layer answer-prediction loss,
respectively.

\subsection{Decomposition and Answering Guided by Retrieved Paths}
\label{sec:llm_reasoning}

Complex questions can be difficult to answer directly, so we decompose them into simpler subquestions. Since intermediate entities and relations may not be explicit in the original question, we use cues from GNN-retrieved paths to guide decomposition and reduce reliance on the LLM's internal knowledge.

Fig.~\ref{fig:figure2}(2) illustrates this workflow. Specifically,  retrieved paths from GNN provide facts connecting topic entities
to candidate answers, but complex questions may require
comparing or combining these facts.
We construct $\mathcal O_q$ from the highest-ranked
candidates in $\mathcal C_q$, their final normalized
scores $p_{q|o}^{L}$, and their associated paths. From these path facts, we construct and select reference
questions $\mathcal M_q$. Each reference in $\mathcal M_q$ expresses a retrieved relation as a question about a specific entity, helping the LLM formulate an ordered subquestion sequence $\mathcal U_q$ for $q$ using relations and entities already retrieved. We also assemble an evidence block $\mathsf{Evid}_q$
from $\mathcal O_q$, which the LLM uses with $q$ and
preceding answers to answer the subquestions sequentially
and aggregate the results into $\widehat{\mathcal A}_q$.

\subsubsection{Decomposition Guided by Relations}
We begin by constructing a collection of reference questions $\mathcal M_q$ to provide relation cues and illustrate the granularity of individual subquestions.
Inspired by the use of atomic questions for decomposition guidance~\cite{liu2025irake}, we convert these triples into reference questions using relation-specific templates.
When a relation-specific template is unavailable, we construct the reference question from the relation text.
After filtering and deduplication, we rank the reference questions using lexical overlap with the original question $q$ and source candidate rank.
We retain up to $N_{\mathrm{ref}}$ reference questions in ranking order to form $\mathcal M_q$.
The following box shows reference questions generated by a relation-specific template and the two fallback forms.
Here, \texttt{\{head\}} denotes the head entity name,
\texttt{\{surface\}} the final segment of the relation label
with underscores replaced by spaces, and
\texttt{\{relation\}} the original relation label.

\begin{murprompt}[unbreakable,colupper=black]{$\mathcal M_q$: Reference Question Templates}
\textbf{1: location.country.currency\_used}\par
What currency does Peru use?\par
\smallskip
\textbf{2: surface-derived fallback}\par
\textit{head = Peru, surface = currency formerly used}\par
What is the currency formerly used of Peru?\par
\smallskip
\textbf{3: literal-relation fallback}\par
\textit{Illustrative input: head = Puno Region, relation = country}\par
What entity is connected to Puno Region by relation "country"?\par
\end{murprompt}

The LLM receives \(q\) and \(\mathcal M_q\) together with the base decomposition prompt adapted from CoopRAG~\cite{ko2025cooprag} and generates a structured response in a single call.
We parse the output and retain at most $J_{\max}$ subquestions in their generated order, obtaining
\begin{equation}
\begin{aligned}
\mathcal U_q
&= R_{\mathrm{dec}}(q,\mathcal M_q)\\
&= (u_{q,1},\ldots,u_{q,J_q}),
\qquad J_q \le J_{\max}.
\end{aligned}
\label{eq:dec}
\end{equation}
Here, $R_{\mathrm{dec}}$ denotes this generation and parsing procedure, $J_q$ is the number of subquestions actually retained, and $J_{\max}$ is the maximum number of retained subquestions.
The box below shows reference questions added to guide decomposition,
the question input, and the output format:

\begin{paperprompt}{Prompt of Generating $\mathcal U_q$}
\paperfield{Instruction}
---\par\smallskip
\paperfield{$\mathcal M_q$}
Reference questions from retrieved KG paths:\par
1. What currency is used in Peru?\par
2. Which country is Puno Region in?\par
3. What currency was formerly used in Peru?\par\smallskip
Use them only as references for decomposition granularity.
Do not answer the original question directly in this step.
Return the same output format as before.\par\medskip
\paperfield{$q$}
Original Question: "In Puno Region's country, what money is used?"\par\smallskip
Output:\par\medskip
\paperfield{Illustrative Output $\mathcal U_q$}
Hop Count: 2\par
Reasoning Structure: First identify the country containing Puno Region, then determine the currency used in that country.\par
Sub-questions: ["Which country is Puno Region in?", "What currency is used in Peru?"]\par
Triple Reasoning Chain: [["Puno Region", "country", "Peru"], ["Peru", "currency used", "\textless{}FILL\textgreater{}"]]\par
\end{paperprompt}

\subsubsection{Answering and Inference}
After obtaining the subquestion sequence $\mathcal U_q$, we call the LLM to answer the subquestions in their generated order while keeping each prompt within the input token budget.

First, we construct an evidence block $\mathsf{Evid}_q$ from up to three highest-ranked candidates in $\mathcal O_q$. For each selected candidate $e_o$, we include its entity
name, final normalized score $p_{q|o}^{L}$, and the triples along its retrieved path in their original KG direction. We serialize $\mathsf{Evid}_q$ as text for inclusion in
the answering and aggregation prompts.

Second, following Least-to-Most prompting~\cite{zhou2023leasttomost},
the LLM answers the generated subquestions in order. For
$i=1,\ldots,J_q$, the answering call is
\begin{equation}
y_{q,i}
=
R_{\mathrm{ans}}\!\left(
q,u_{q,i},\mathsf{Evid}_q,\mathcal H_{q,i-1}
\right),
\label{eq:sequential_answering}
\end{equation}
where $R_{\mathrm{ans}}$ denotes an LLM answering call,
$y_{q,i}$ is the answer to $u_{q,i}$, and
$\mathcal H_{q,i-1}
=\langle(u_{q,j},y_{q,j})\rangle_{j=1}^{i-1}$
contains the preceding subquestions and their answers.
The initial history $\mathcal H_{q,0}$ is empty. After each
call, we append $(u_{q,i},y_{q,i})$ to the history while
reusing the evidence assembled for $q$.

After all subquestions have been answered, a separate LLM
call combines $q$, $\mathsf{Evid}_q$, and the complete history
$\mathcal H_{q,J_q}$ to generate the final answer set
$\widehat{\mathcal A}_q$. The aggregation prompt directs
the LLM to answer the original question using the retrieved
evidence and intermediate answers. Decomposition, sequential
answering, and final aggregation use the same LLM with
different prompts. Inference routing, evidence configuration,
prompt templates, and execution details are provided in
Appendix~\ref{app:routing}.

\section{Experiments}
\label{sec:experiments}

\subsection{Experimental Setup}
\label{sec:experimental_setup}
  
\noindent
\textbf{Datasets.} We evaluate on two widely used KGQA benchmarks,
WebQuestionsSP (WebQSP)~\cite{yih2016value} and
ComplexWebQuestions (CWQ)~\cite{talmor2018web},
 both grounded in Freebase
~\cite{bollacker2008freebase}. WebQSP contains natural-language
questions with structured annotations, while CWQ introduces
compositional constraints that require more complex reasoning. 
Following the established subgraph-based KGQA setting~\cite{mavromatis2022rearev,mavromatis2025gnnrag,
liu2025dualreasoning}, retrieval is performed on preprocessed
question-specific Freebase subgraphs rooted at linked topic
entities.
Table~\ref{tab:dataset_statistics} summarizes the question splits.

\noindent
\textbf{Baselines.} We compare Mu$\mathrm{R}^{2}$ with five categories of baselines:
1) \textit{embedding-based methods}, including
KV-Mem~\cite{miller2016kvmem},
EmbedKGQA~\cite{saxena2020embedkgqa},
TransferNet~\cite{shi2021transfernet}, and Rigel~\cite{sen2021rigel}; 
2) \textit{GNN-based KGQA}, including GraftNet~\cite{sun2018graftnet},
PullNet~\cite{sun2019pullnet}, NSM and NSM+h~\cite{he2021nsm},
SR+NSM(+E2E)~\cite{zhang2022subgraphretrieval},
SQALER~\cite{atzeni2021sqaler}, UniKGQA~\cite{jiang2022unikgqa}, and ReaRev (including ReaRev + $\text{LM}_{\text{SR}}$)~\cite{mavromatis2022rearev}; 
3) \textit{direct LLM answering}, including Flan-T5-XL~\cite{chung2024scaling},
Alpaca-7B~\cite{taori2023alpaca},
Llama~2-Chat (7B)~\cite{touvron2023llama2},
ChatGPT~\cite{openai2022chatgpt}, and
ChatGPT+CoT~\cite{openai2022chatgpt,wei2022chainofthought}; 
4) \textit{KG+LLM methods}, including KD-CoT~\cite{wang2023kdcot},
StructGPT~\cite{jiang2023structgpt}, KB-BINDER~\cite{li2023kbbinder},
ToG with Llama~2-70B, ChatGPT, and GPT-4~\cite{sun2024thinkongraph},  RoG~\cite{luo2024rog}, and SubgraphRAG~\cite{li2025subgraphrag}; 
5) \textit{GNN+LLM methods}, including 
G-Retriever~\cite{he2024gretriever},
GNN-RAG~\cite{mavromatis2025gnnrag},
DualR~\cite{liu2025dualreasoning}, and RPO-RAG~\cite{um2026rporag}.
 Given the different LLM backbones used in prior studies,
Table~\ref{tab:main_result} presents the main comparison,
including Mu$\mathrm{R}^{2}$ with two commonly used reasoners:
a fine-tuned Llama~2-Chat (7B) model~\cite{touvron2023llama2} and the proprietary
GPT-4o model~\cite{openai2024gpt4o}. To examine performance under more model configurations, 
we further compare methods by different reasoner backbones in the
following sections.

\noindent
\textbf{Evaluation Metrics.} Following standard KGQA evaluation
~\cite{mavromatis2025gnnrag,liu2025dualreasoning}, we report Hits@1 (H@1) and macro-averaged answer F1 as percentages
for the main comparison.
H@1 measures whether the top-ranked predicted answer matches the ground-truth answer set, while F1 balances precision and recall across the full set of predicted answers.
All scores are averaged across questions and reported
as percentages.

\noindent
\textbf{Implementation Details.} We use a frozen Llama~2-Chat (13B) encoder
~\cite{touvron2023llama2} with $d_{\mathrm{LLM}}=5120$.
We set the GNN hidden dimension $d = 256$, the alignment projector hidden dimension $d_{\mathrm{align}} = 1024$, and propagation steps $L = 3$.
Separate retrievers are trained on WebQSP and CWQ using Adam
with a batch size of 20 and initial learning rates of
$10^{-5}$ and $5\times10^{-6}$, respectively.
We apply exponential learning-rate decay and select the
checkpoint with the highest validation entity-ranking H@1.
The remaining hyperparameters are provided in 
 Appendix~\ref{app:training_configuration}.

\begin{table}[!t]
\caption{Question split sizes for the preprocessed WebQSP and CWQ datasets.}
\label{tab:dataset_statistics}
\centering
\begin{tabular}{lrrr}
\toprule
Dataset & Train & Dev & Test \\
\midrule
WebQSP & 2,848 & 250 & 1,639 \\
CWQ & 27,639 & 3,519 & 3,531 \\
\bottomrule
\end{tabular}
\end{table}

\begin{table}[!t]
\caption{Overall results on WebQSP and CWQ (\%).
Results use different backbones and adaptation settings.
The best and second-best results in each column are shown
in bold and underlined, respectively.}
\label{tab:main_result}
\centering
\renewcommand{\arraystretch}{1.05}
\setlength{\tabcolsep}{5.5pt}
\begin{tabular}{@{}clcccc@{}}
\toprule
\multirow{2}{*}{\textbf{Type}}
&
\multirow{2}{*}{\textbf{Method}}
&
\multicolumn{2}{c}{\textbf{WebQSP}}
&
\multicolumn{2}{c}{\textbf{CWQ}}
\\
\cmidrule(lr){3-4}
\cmidrule(lr){5-6}
&
&
H@1 & F1
&
H@1 & F1
\\
\midrule

\multirow{4}{*}{
\rotatebox[origin=c]{90}{\itshape Embedding}
}
& KV-Mem
& 46.7 & 38.6 & 21.1 & -- \\
& EmbedKGQA
& 66.6 & -- & -- & -- \\
& TransferNet
& 71.4 & -- & 48.6 & -- \\
& Rigel
& 73.3 & -- & 48.7 & -- \\

\midrule

\multirow{9}{*}{
\rotatebox[origin=c]{90}{\itshape GNN}
}
& GraftNet
& 66.7 & 62.4 & 36.8 & 32.7 \\
& PullNet
& 68.1 & -- & 45.9 & -- \\
& NSM
& 68.7 & 62.8 & 47.6 & 42.4 \\
& SR+NSM(+E2E)
& 69.5 & 64.1 & 50.2 & 47.1 \\
& NSM+h
& 74.3 & 67.4 & 48.8 & 44.0 \\
& SQALER
& 76.1 & -- & -- & -- \\
& UniKGQA
& 77.2 & 72.2 & 51.2 & 49.1 \\
& ReaRev
& 76.4 & 70.9 & 52.9 & 47.8 \\
& ReaRev + LM$_{\mathrm{SR}}$
& 77.5 & 72.8 & 53.3 & 49.7 \\

\midrule

\multirow{5}{*}{
\rotatebox[origin=c]{90}{\itshape LLM}
}
& Flan-T5-XL
& 31.0 & -- & 14.7 & -- \\
& Alpaca-7B
& 51.8 & -- & 27.4 & -- \\
& Llama~2-7B
& 64.4 & -- & 34.6 & -- \\
& ChatGPT
& 66.8 & -- & 39.9 & -- \\
& ChatGPT+CoT
& 75.6 & -- & 48.9 & -- \\

\midrule

\multirow{7}{*}{
\rotatebox[origin=c]{90}{\itshape KG+LLM}
}
& KD-CoT
& 68.6 & 52.5 & 55.7 & -- \\
& StructGPT
& 72.6 & -- & -- & -- \\
& KB-BINDER
& 74.4 & -- & -- & -- \\
& ToG (Llama~2-70B)
& 68.9 & -- & 57.6 & -- \\
& ToG (ChatGPT)
& 76.2 & -- & 58.9 & -- \\
& ToG (GPT-4)
& 82.6 & -- & \textbf{69.5} & -- \\
& RoG
& 80.0 & 70.8 & 57.9 & 56.2 \\

\midrule

\multirow{6}{*}{
\rotatebox[origin=c]{90}{\itshape GNN+LLM}
}
& G-Retriever
& 70.1 & -- & -- & -- \\
& GNN-RAG
& 80.6 & 71.3 & 61.7 & 59.4 \\
& DualR
& 81.5 & 71.6 & 65.3 & \underline{62.1} \\
& RPO-RAG
& 81.8 & \underline{77.8} & 60.9 & 59.2 \\
&
\cellcolor{gray!15}Mu$\mathrm{R}^{2}$ (Llama~2-7B)
&
\cellcolor{gray!15}\underline{84.5}
&
\cellcolor{gray!15}\textbf{81.3}
&
\cellcolor{gray!15}66.9
&
\cellcolor{gray!15}\textbf{65.0}
\\

&
\cellcolor{gray!15}Mu$\mathrm{R}^{2}$ (GPT-4o)
&
\cellcolor{gray!15}\textbf{86.4}
&
\cellcolor{gray!15}58.3
&
\cellcolor{gray!15}\underline{68.0}
&
\cellcolor{gray!15}58.0
\\

\bottomrule
\end{tabular}
\end{table}

\subsection{Main Results}
Table~\ref{tab:main_result} summarizes the main performance comparison on WebQSP and CWQ. The results reveal a clear pattern across method categories.
Methods combining GNN-based retrieval with LLM reasoning
consistently rank among the top-performing approaches across
both datasets and both evaluation metrics.  This pattern supports
the complementarity of structured graph retrieval and language
reasoning for KGQA: the former identifies grounded relational
evidence, while the latter interprets and uses that evidence
to answer natural-language questions.

Mu$\mathrm{R}^{2}$ further advances the performance of this
GNN+LLM family.  The most informative comparison is among systems using a
Llama~2-7B reasoner. Under this setting,
Mu$\mathrm{R}^{2}$ achieves the best reported results on
both datasets and both metrics. On WebQSP, it obtains
84.5 H@1 and 81.3 F1, improving over RPO-RAG, the
strongest previous 7B-based GNN+LLM system on this dataset,
by 2.7 and 3.5 points, respectively. On CWQ,
Mu$\mathrm{R}^{2}$ reaches 66.9 H@1 and 65.0 F1,
exceeding the strongest corresponding results from DualR by
1.6 and 2.9 points. These results demonstrate that the
improvements are retained when the compared systems use the
same backbone family and parameter scale, rather than relying
on a larger proprietary reasoner. The highest CWQ H@1 in the table is 69.5, obtained by
ToG (GPT-4). This result is not directly comparable with the
primary 7B configuration of Mu$\mathrm{R}^{2}$: ToG uses
GPT-4 for interactive graph exploration, whereas our primary
configuration uses a fine-tuned Llama~2-Chat (7B) reasoner.
Its 2.6-point advantage over the 7B Mu$\mathrm{R}^{2}$
configuration may therefore reflect differences in both the
reasoning framework and the underlying language model. Overall, Mu$\mathrm{R}^{2}$ establishes the best reported
performance among the compared Llama~2-7B systems on both
benchmarks and both metrics. With GPT-4o, Mu$\mathrm{R}^{2}$ reaches higher H@1 but lower F1, as the unadapted GPT-4o model tends to output a single answer rather than complete answer sets on multi-answer questions.

\begin{table}[!t]
\caption{Results across language-model backbones on WebQSP and CWQ (\%). All backbone groups are evaluated using H@1. {\normalfont\itshape Direct} denotes the standalone backbone.}
\label{tab:main_results}
\centering

\renewcommand{\arraystretch}{1}
\setlength{\tabcolsep}{4pt}

\sbox0{%
\begin{tabular}{
@{}
>{\raggedright\arraybackslash}p{1.55cm}
l
cc
@{}
}
\toprule
\textbf{Backbone}
&
\textbf{Method}
&
\textbf{WebQSP}
&
\textbf{CWQ}
\\
\midrule

\multirow{5}{*}{GPT-4o}
& Direct       & 61.8 & 38.2 \\
& RoG          & \underline{85.1} & \underline{63.8} \\
& SubgraphRAG  & 84.6 & 60.3 \\
& GNN-RAG      & 76.6 & 61.4 \\
&
\cellcolor{gray!15}\textbf{Mu$\mathrm{R}^{2}$}
&
\cellcolor{gray!15}\textbf{86.4}
&
\cellcolor{gray!15}\textbf{68.0}
\\

\midrule

\multirow{4}{*}
{
\shortstack[l]{Flan-T5-\\XL}
}

& Direct       & 30.9 & 14.6 \\
& RoG          & 67.9 & 37.8 \\
& GNN-RAG      & \underline{75.2} & \underline{51.4} \\
&
\cellcolor{gray!15}\textbf{Mu$\mathrm{R}^{2}$}
&
\cellcolor{gray!15}\textbf{77.6}
&
\cellcolor{gray!15}\textbf{56.6}
\\

\midrule

\multirow{5}{*}
{
\shortstack[l]{Llama~2-\\13B}
}
& Direct       & 40.9 & 22.1 \\
& RoG          & 72.0 & \underline{58.8} \\
& GNN-RAG      & 66.8 & 45.1 \\
& DualR        & \underline{78.3} & 58.0 \\
&
\cellcolor{gray!15}\textbf{Mu$\mathrm{R}^{2}$}
&
\cellcolor{gray!15}\textbf{80.0}
&
\cellcolor{gray!15}\textbf{59.9}
\\

\midrule

\multirow{5}{*}{
\shortstack[l]{DeepSeek-\\V4-Flash}
}
& Direct       & 56.5 & 55.2 \\
& RoG          & \textbf{87.2} & \underline{64.3} \\
& SubgraphRAG  & 81.6 & 57.7 \\
& GNN-RAG      & 83.2 & 63.4 \\
&
\cellcolor{gray!15}\textbf{Mu$\mathrm{R}^{2}$}
&
\cellcolor{gray!15}\underline{84.5}
&
\cellcolor{gray!15}\textbf{67.2}
\\

\bottomrule
\end{tabular}%
}%
\usebox0\par
\vspace{3pt}
\parbox[t]{\wd0}{\footnotesize Within each group, the best and second-best results are shown in bold and underlined, respectively.}
\end{table}

\subsection{Backbone Comparisons}

To examine whether the effectiveness of Mu$\mathrm{R}^{2}$
extends across different reasoners, we train the retriever
using fixed embeddings from Llama~2-Chat (13B).
For each dataset, the trained retriever and its exported
paths remain unchanged across our backbone configurations.
Only the downstream LLM reasoner is replaced at inference. 
Thus, the comparison evaluates how different reasoners
benefit from the same retrieved paths, without retraining
the retriever for each backbone.
The evaluation covers
GPT-4o, Flan-T5-XL, Llama~2-Chat (13B), and
DeepSeek-V4-Flash, spanning language models with different
architectures, scales, and capabilities. This design reduces
backbone-related confounding and examines whether the
effectiveness of Mu$\mathrm{R}^{2}$ transfers across different
reasoners.

Mu$\mathrm{R}^{2}$ ranks first in seven of the eight
backbone--dataset combinations in Table~\ref{tab:main_results}.
 Both GNN-RAG and RoG are evaluated with all four backbones. Relative to GNN-RAG, Mu$\mathrm{R}^{2}$ improves performance on both datasets under every backbone. The H@1 gains range from 1.3 to 13.2 percentage points on WebQSP and from 3.8 to 14.8 percentage points on CWQ. In particular, the improvements are
largest with Llama~2-Chat (13B), reaching 13.2 points on
WebQSP and 14.8 points on CWQ. The positive gains across
all eight comparisons indicate that the effectiveness of
Mu$\mathrm{R}^{2}$ is not confined to a single reasoner,
although their varying magnitudes show that the benefit remains
backbone dependent.

The only exception to the first-place results occurs with DeepSeek-V4-Flash on WebQSP, where Mu$\mathrm{R}^{2}$ achieves 84.5 H@1 and trails RoG by 2.7 percentage points.
On the more complex CWQ benchmark with the same backbone, however, Mu$\mathrm{R}^{2}$ obtains 67.2 H@1, exceeding RoG by 2.9 percentage points and highlighting the benefit of retrieval-guided decomposition for multi-hop compositional questions.

\subsection{Ablation Study}
We conduct component-wise ablations to examine how each
proposed mechanism contributes to the mutual guidance between
graph retrieval and language reasoning. On the retrieval side,
\emph{w/o alignment} removes the answer-conditioned
alignment between GNN entity states and LLM semantic
representations. The retriever therefore learns candidate
representations only from the original entity-ranking
supervision, without direct guidance from the language semantics
of the corresponding question--answer pairs.
\emph{w/o path-aware ranking} disables the use of accumulated
path relevance in candidate ranking, such that candidates are
selected solely according to their learned entity states.
On the reasoning side, \emph{w/o RG decomposition} removes retrieval-guided question decomposition and sequential subquestion answering, such that the LLM answers the original question $q$ directly from the retrieved evidence $\mathsf{Evid}_q$. These variants respectively evaluate the contributions
of semantic representation guidance, path-aware evidence
selection, and retrieval-guided language reasoning.

Table~\ref{tab:ablation} evaluates the three proposed mechanisms with the unadapted 13B and fine-tuned 7B Llama~2-Chat reasoners on WebQSP and CWQ. Each variant removes one mechanism while retaining
the remaining framework.

\begin{table}[!t]
\caption{Ablation results with Llama~2-Chat backbones on WebQSP and CWQ (\%).}

\label{tab:ablation}
\centering
\renewcommand{\arraystretch}{1.12}
\setlength{\tabcolsep}{5pt}
\begin{tabular}{@{}llcccc@{}}
\toprule
\multirow{2}{*}{\textbf{Dataset}}
& \multirow{2}{*}{\textbf{Setting}}
& \multicolumn{2}{c}{\textbf{13B}}
& \multicolumn{2}{c}{\textbf{7B}} \\
\cmidrule(lr){3-4}\cmidrule(lr){5-6}
& & \textbf{H@1} & \textbf{F1} & \textbf{H@1} & \textbf{F1} \\
\midrule
\multirow{4}{*}{WebQSP}
& w/o alignment & 72.2 & 48.0& 82.1&54.7  \\
& w/o path-aware ranking    & 74.8& 53.9& 76.1 & 49.7 \\
& w/o RG decomposition & 77.3& 51.6& 82.2 & 54.4 \\
& Full Model & \textbf{80.0} & \textbf{64.3} & \textbf{84.5} & \textbf{81.3} \\
\midrule
\multirow{4}{*}{CWQ}
& w/o alignment & 52.9 & 46.2 & 64.1& 56.0 \\
& w/o path-aware ranking    & 53.3 & 46.6 & 64.3 & 55.2 \\
& w/o RG decomposition  & 57.5 & 48.2 & 62.7 & 53.6 \\
& Full Model & \textbf{59.9} & \textbf{54.4} & \textbf{66.9} & \textbf{65.0} \\
\bottomrule
\end{tabular}
\end{table}

\begin{figure}[!t]
    \centering
    \includegraphics[width=\columnwidth,height=0.24\textheight,keepaspectratio]{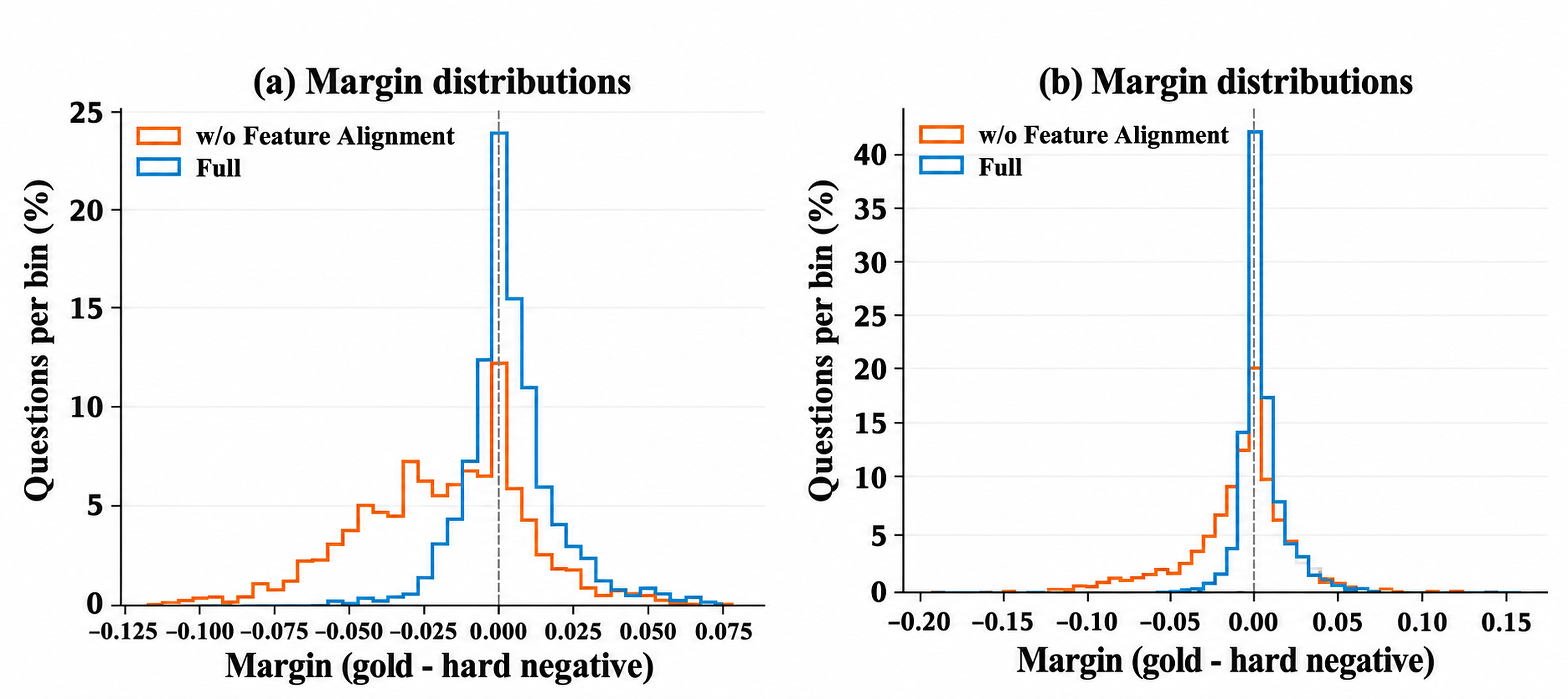}
    \caption{
    Answer--negative semantic margin distributions on (a) WebQSP and (b) CWQ. Blue (\texttt{Full}) and orange (\texttt{w/o Feature Alignment}) curves denote the full model and the variant without semantic feature alignment, respectively. The vertical dashed line marks zero; positive margins favor gold answers.
    }
    \label{fig:semantic_margins}
\end{figure}

\noindent
\textbf{Effect of semantic alignment.}
Removing semantic alignment consistently reduces performance
across both datasets and reasoner scales. The decreases range
from 2.4 to 7.8 points in H@1 and from 8.2 to 26.6 points
in F1. This result shows that question--answer semantics provides
useful supervision beyond conventional candidate-ranking
objectives. 
To examine the associated changes in entity representations,
we compare question-level semantic margins with and without
alignment. Each margin is the mean cosine similarity of
projected correct-answer entity states to the target derived
from the question and its annotated answers, minus the
corresponding mean for selected hard negatives.
Positive margins favor correct answers.
Fig.~\ref{fig:semantic_margins} shows reduced negative tails
on both datasets, particularly on WebQSP, and a sharper
peak near zero on CWQ after alignment.
These patterns suggest fewer strongly unfavorable comparisons
for correct answers, although the concentration near zero
indicates that clear separation is not achieved for every
question.

\noindent
\textbf{Effect of path-aware ranking.}
Removing accumulated path relevance from candidate ranking
decreases H@1 by 2.6 to 8.4 percentage points and F1 by
7.8 to 31.6 percentage points across the four settings. Candidate selection based only on
final entity states is therefore less effective than selection
that also considers accumulated traversal relevance. This
supports our use of path-level information as a complementary
signal for ranking candidate entities and selecting the evidence
subsequently supplied to the LLM.

\noindent
\textbf{Effect of retrieval-guided decomposition.}
Removing retrieval-guided decomposition reduces H@1 by 2.3 to 4.2 percentage points and F1 by 6.2 to 26.9 percentage points. Using reference questions from retrieved paths to guide subquestion generation, sequential answering, and final aggregation helps the LLM organize intermediate reasoning steps, and the larger F1 reductions show its benefit for recovering complete answer sets.

\noindent
\textbf{Relative contributions.}
Removing semantic alignment causes the largest decreases
in both H@1 and F1 with the 13B reasoner on both datasets.
With the 7B reasoner, removing path-aware ranking has the largest effect on WebQSP, whereas removing retrieval-guided decomposition has the largest effect on CWQ. Although removing retrieval-guided decomposition yields the smallest H@1 decrease in three of the four settings, the corresponding F1 decreases remain 6.2 to 26.9 percentage points.
Its contribution to answer-set quality is therefore
understated by H@1 alone. Overall, the ablations support both
directions of mutual guidance in Mu$\mathrm{R}^{2}$: language
semantics improves graph representation learning and evidence
selection, while retrieved graph relations improve language
reasoning. The ablation effects are not necessarily additive,
because retrieval-side changes can also alter the candidate paths
subsequently provided to the reasoner.


\subsection{Hyperparameter Sensitivity}
We analyze the hyperparameters $\alpha_1$ and $\alpha_2$
in the retriever training objective, together with
$\lambda_p$, which controls the contribution of accumulated
path relevance to candidate ranking.

\begin{figure}[!t]
    \centering
    \includegraphics[width=\columnwidth,height=0.27\textheight,keepaspectratio]{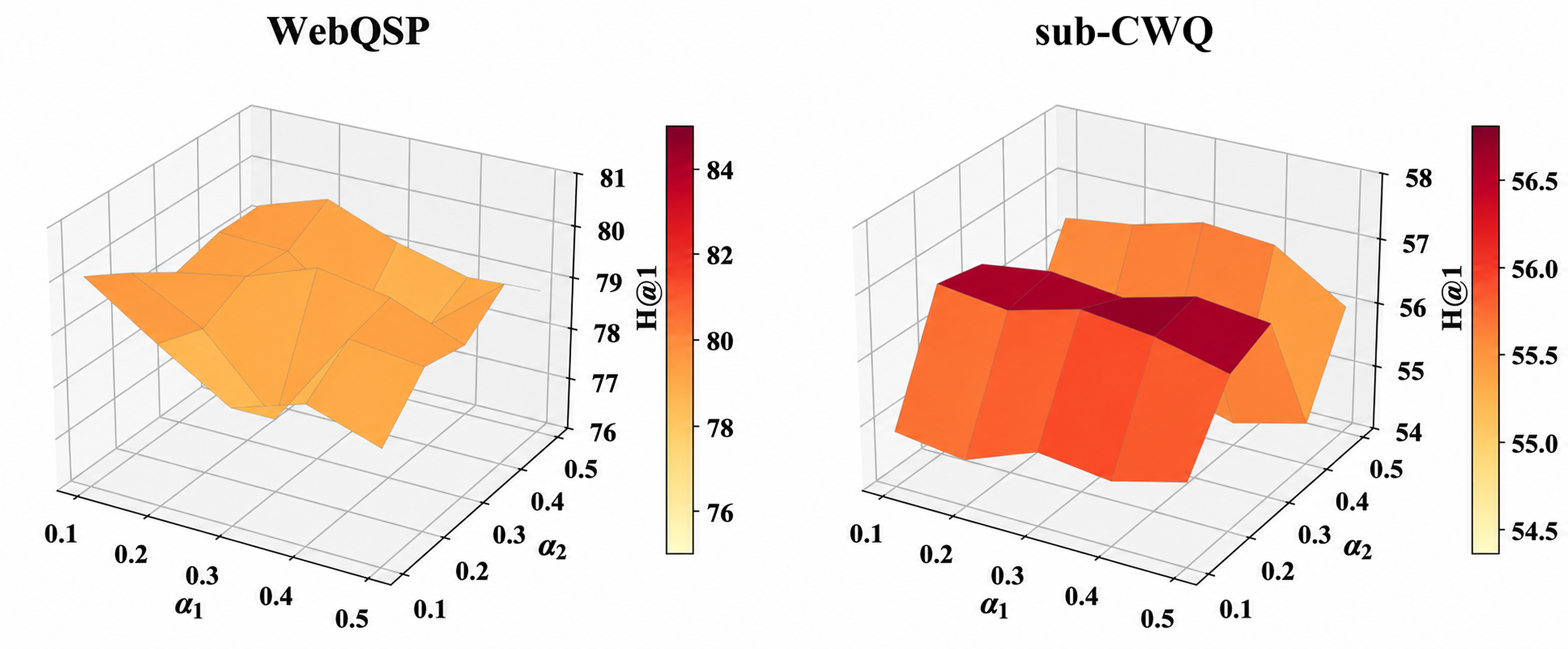}
    \caption{Hits@1 sensitivity to the feature-alignment weight $\alpha_1$ and intermediate-ranking weight $\alpha_2$ on WebQSP (left) and sub-CWQ (right). Each weight ranges from 0.1 to 0.5 in steps of 0.1, yielding 25 configurations per dataset. The plots use different vertical and color scales.}
    \label{fig:hyperparameters}
\end{figure}
\noindent
\textbf{Training Objective Weights.}
The weights $\alpha_1$ and $\alpha_2$ control
answer-conditioned semantic feature alignment and
intermediate ranking supervision, respectively.
To examine the balance between these auxiliary objectives,
we jointly vary both weights over
$\{0.1,0.2,0.3,0.4,0.5\}$, yielding 25 configurations
per dataset.
For this joint analysis, we construct \textit{sub-CWQ} using CWQ subgraphs matched in size to those of WebQSP. As shown in Fig.~\ref{fig:hyperparameters}, H@1 ranges from 77.4 to 80.0 on WebQSP and from 54.4 to 56.8 on sub-CWQ.
WebQSP achieves its highest score at
$(\alpha_1,\alpha_2)=(0.1,0.1)$, favoring relatively light
auxiliary weighting within the tested grid.
Meanwhile, sub-CWQ is more sensitive to the intermediate-ranking weight $\alpha_2$ than to the alignment weight $\alpha_1$.
Increasing either weight does not consistently improve
performance, suggesting that stronger auxiliary supervision
is not uniformly beneficial.

\begin{figure}[!t]
    \centering
    \includegraphics[width=\columnwidth,height=0.27\textheight,keepaspectratio]{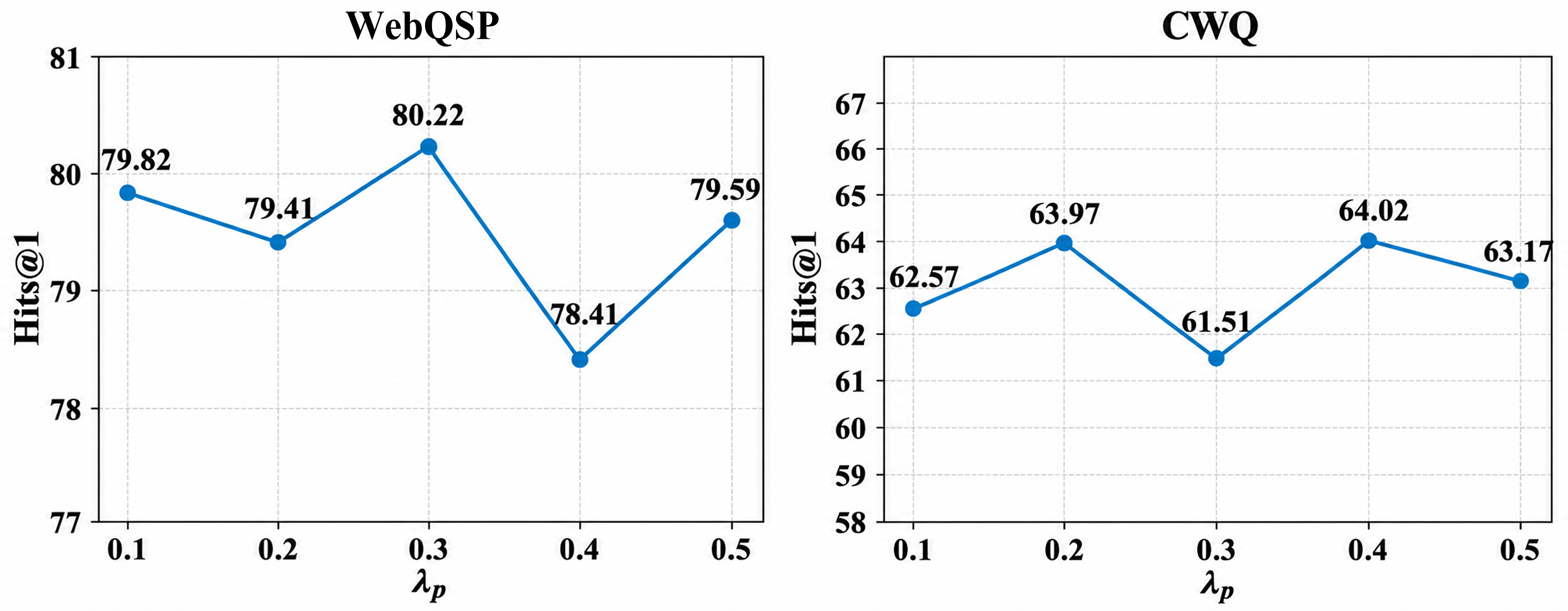}
    \caption{H@1 sensitivity to the path-score weight
    $\lambda_p$ on WebQSP (left) and CWQ (right).
    The two panels use different vertical scales.}
    \label{fig:path_score_sensitivity}
\end{figure}
\noindent
\textbf{Accumulated Path-Score Weight.}
Path-aware candidate ranking combines entity-state scores
with the relevance accumulated along retained graph
traversals. The coefficient $\lambda_p$ determines the
contribution of this path signal to candidate selection.
The purpose of this analysis is to examine how strongly
candidate ranking should rely on accumulated path relevance
and whether QA performance is sensitive to this weighting.

We vary $\lambda_p$ from 0.1 to 0.5 in steps of 0.1.
Fig.~\ref{fig:path_score_sensitivity} shows non-monotonic
H@1 trends on both datasets, with the highest tested scores
at $\lambda_p=0.3$ on WebQSP and $\lambda_p=0.4$ on CWQ.
Although the peak shifts slightly from $\lambda_p = 0.3$ on WebQSP to $\lambda_p = 0.4$ on CWQ, performance remains stable across moderate values: for instance, $\lambda_p = 0.2$ on CWQ achieves 63.97, only 0.05 points below the maximum at $0.4$, showing that moderate path-score weighting consistently yields competitive results.

\subsection{Case Study}
\label{sec:case_study}

\begin{figure}[!t]
    \centering
    \includegraphics[width=\columnwidth,height=0.50\textheight,keepaspectratio]{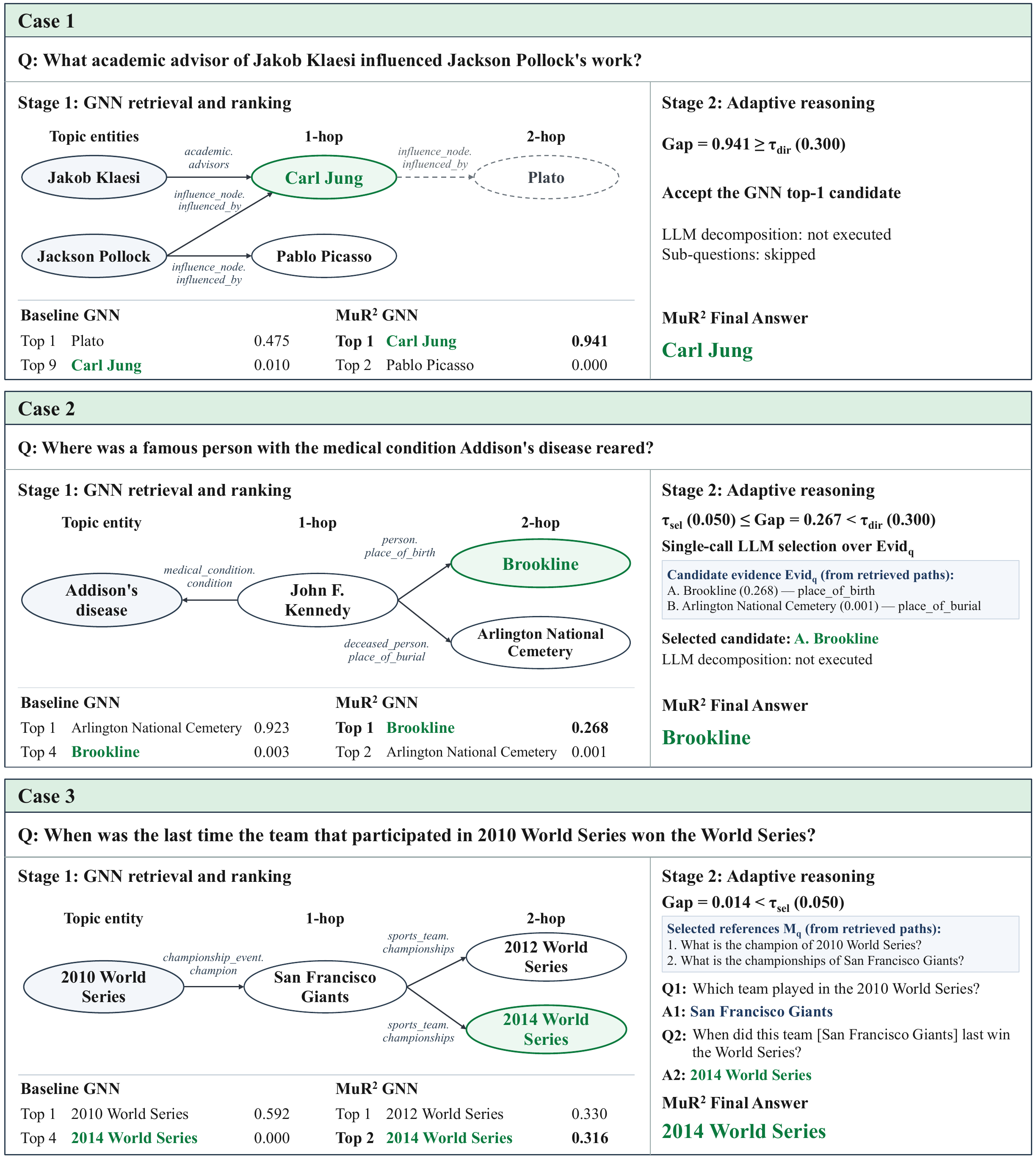}
    \caption{Examples of reasoning chains and knowledge paths generated by Mu$\mathrm{R}^{2}$. In Stage~2, $\mathrm{Gap}$ denotes the top-two candidate score gap, and $\tau_{\mathrm{dir}}$ and $\tau_{\mathrm{sel}}$ are the thresholds for direct candidate acceptance and single-call LLM selection (see Appendix~\ref{app:routing}).}
    \label{fig:case_study}
\end{figure}

Fig.~\ref{fig:case_study} presents three cases illustrating the effectiveness of language-guided GNN retrieval and retrieval-guided decomposition in Mu$\mathrm{R}^{2}$.
Cases~1 and~2 show that language-guided GNN retrieval improves candidate ranking by promoting correct answers from low ranks under the baseline GNN to first place.
In Case~1, the baseline GNN ranks the two-hop distractor Plato first and assigns a low rank to Carl Jung, whereas the GNN retriever in Mu$\mathrm{R}^{2}$ captures both the advisor and influence constraints and places Carl Jung first.
In Case~2, along the paths through John F. Kennedy, the baseline GNN ranks the burial place Arlington National Cemetery ahead of Brookline, whereas the GNN retriever in Mu$\mathrm{R}^{2}$ distinguishes the birthplace relation from the burial relation and promotes Brookline from a low rank to first place.
Because the GNN retriever already places the correct entities well ahead of competing candidates, both questions are answered correctly without question decomposition.
Case~3 further shows how retrieval-guided decomposition complements GNN retrieval when leading candidates remain nearly tied.
In Case~3, the GNN retriever in Mu$\mathrm{R}^{2}$ first improves over the baseline GNN by raising the correct answer, 2014 World Series, from a low rank to second place, closely behind 2012 World Series.
Retrieval-guided decomposition then breaks the question into ordered subquestions based on the retrieved relations, through which the LLM identifies San Francisco Giants, resolves the temporal constraint, and selects 2014 World Series as the final answer.
Overall, these cases illustrate how Mu$\mathrm{R}^{2}$ strengthens GNN candidate ranking through language guidance and resolves close competition between top candidates through retrieval-guided decomposition.

\section{Conclusion and Future Work}
\label{sec:conclusion}
In this paper, we propose Mu$\mathrm{R}^{2}$, a framework for KGQA that coordinates GNN retrieval and LLM reasoning through mutual guidance. Answer-conditioned semantic feature alignment supplements
answer-entity supervision with question-answer semantics, while path-aware candidate ranking incorporates accumulated path relevance into evidence selection.
Retrieved path facts are then converted into reference questions that guide LLM question decomposition.
Experiments on WebQSP and CWQ show KGQA performance gains
with multiple LLM reasoners.
Ablation studies support the contributions of all three
mechanisms and show that their relative effects vary
across datasets and reasoners.
These findings support using language semantics to guide
retrieval feature learning and evidence selection,
and retrieved relations to guide question interpretation
and decomposition.
Future work will focus on three directions:
(1) improving inference routing to better account for
relation and temporal constraints in questions;
(2) reducing reliance on relation-specific templates
for reference question generation; and
(3) evaluating the framework on knowledge graphs
from different domains.

\appendices

\section{Inference Details}
\label{app:routing}

\subsection{Textual Evidence Block}

This block is constructed before decomposition and independently of reference question selection. The selected candidates are assigned labels A, B, and C as applicable, and their information is combined into a textual evidence block.
\begin{murprompt}{$\mathsf{Evid}_q$: Retrieved Candidate-Path Block}
\textbf{\#\#\# Evidence}\par
A. \{candidate\_1\} (evidence score: \{score\_1\})\par
\{evidence: \{path\_facts\_1\}\}\par
\promptgap
B. \{candidate\_2\} (evidence score: \{score\_2\})\par
\{evidence: \{path\_facts\_2\}\}\par
\promptgap
C. \{candidate\_3\} (evidence score: \{score\_3\})\par
\{evidence: \{path\_facts\_3\}\}\par
\end{murprompt}

\subsection{Sequential Answering and Final Aggregation}

The following prompts are used for sequential answering and
final aggregation, respectively. The history field is omitted
for the first subquestion.

\begin{murprompt}{Sequential Subquestion Answering Prompt}
\textbf{\#\#\# Instruction}\promptgap
You answer one sub-question in a multi-hop reasoning chain.
Treat the supporting knowledge graph facts as evidence, not a multiple-choice menu: if the answer is among them, name it; if it is not, answer from your own knowledge.
Output ONLY the answer entity (or short entity phrase) --- no option labels (A/B/C/D/E), no explanations, no extra sentences.\par
\promptgap
\textbf{\#\#\# Original Question}\par
\{question\}\par
\promptgap
\textbf{\#\#\# History}\par
\textbf{\#\#\# Q1:} \{previous\_subquestion\_1\}\par
\textbf{\#\#\# A1:} \{previous\_answer\_1\}\par
\textbf{\#\#\# Q2:} \{previous\_subquestion\_2\}\par
\textbf{\#\#\# A2:} \{previous\_answer\_2\}\par
\promptgap
\textbf{\#\#\# Current Sub-question}\par
\{current\_subquestion\}\par
\promptgap
\textbf{\#\#\# Evidence}\par
\{evidence\}\par
\promptgap
\textbf{\#\#\# Output}\par
\{answer\_entity\}\par
\end{murprompt}

\begin{murprompt}{Final Answer Aggregation Prompt}
\textbf{\#\#\# Instruction}\promptgap
You produce the final answer to a multi-hop knowledge-graph question.
You are given the original question, supporting knowledge graph facts, and a chain of intermediate sub-question answers.
Combine them to output ONLY the final answer entity (or entities). Rules:\par
\promptgap
- Answer the original question's final target, not an intermediate entity from the reasoning chain. Intermediate entities such as people, teams, countries, venues, products, films, or organizations may appear in the chain --- use them only as bridges.\par
- Silently check the answer-type match before answering: if the question asks `when' or `what year', answer a date/year, not a team/person/place; if it asks for a government type, answer the political system, not the country; if it asks for a venue/place, answer the venue/place, not the team or owner; if it asks what can be seen/visited, answer the attraction, not the island/country.\par
- No labels (A/B/C/D/E), no explanations, no full sentences.\par
- If multiple distinct entities answer the question, join them with ` ; '.\par
- Prefer an entity that appears in the supporting facts; if the chain concluded an entity NOT in the facts but consistent with the question, you may still output it.\par
- Output the entity name itself, not a description of it.\par
\promptgap
\textbf{\#\#\# Original Question}\par
\{question\}\par
\promptgap
\textbf{\#\#\# Reasoning Chain}\par
\textbf{\#\#\# Q1:} \{previous\_subquestion\_1\}\par
\textbf{\#\#\# A1:} \{previous\_answer\_1\}\par
\textbf{\#\#\# Q2:} \{previous\_subquestion\_2\}\par
\textbf{\#\#\# A2:} \{previous\_answer\_2\}\par
\promptgap
\textbf{\#\#\# Supporting Facts}\par
\{evidence\}\par
\promptgap
\textbf{\#\#\# Output}\par
\{final\_answer\_entity\_1\} ; \{final\_answer\_entity\_2\}\par
\end{murprompt}

\subsection{Score-Guided Routing}

To reduce unnecessary LLM calls, we select among different inference procedures based on the GNN candidate entity scores $p_{q|o}^{L}$. If retrieval returns no candidates, the LLM answers $q$ directly without KG evidence. For nonempty retrieval, let $\rho_1$ and $\rho_2$ denote
the highest and second-highest candidate scores, respectively,
with $\rho_2=0$ for a single candidate. We define the top-two score gap as $\Delta_q=\rho_1-\rho_2$ (denoted as $\mathrm{Gap}$ in Fig.~\ref{fig:case_study}). Let $\tau_{\mathrm{dir}}$ and $\tau_{\mathrm{sel}}$ denote the minimum score gaps for direct candidate acceptance and LLM candidate selection, respectively, where $\tau_{\mathrm{sel}} < \tau_{\mathrm{dir}}$, and let $\tau_{\mathrm{guide}}$ denote the minimum top candidate score required for reference-guided decomposition. In all experiments, we set $\tau_{\mathrm{dir}}=0.30$, $\tau_{\mathrm{sel}}=0.05$, and $\tau_{\mathrm{guide}}=0.05$.
We return the top candidate without an LLM call
if $\Delta_q\geq\tau_{\mathrm{dir}}$,
prompt the LLM to answer $q$ directly from the evidence block $\mathsf{Evid}_q$ in a single call
if $\tau_{\mathrm{sel}}\leq\Delta_q<\tau_{\mathrm{dir}}$,
and otherwise decompose the question.

In the decomposition branch, we use the reference questions in $\mathcal M_q$ to guide decomposition if $\rho_1\geq\tau_{\mathrm{guide}}$ and usable reference questions are available. Otherwise, we use the base decomposition prompt without reference questions.
After decomposition, we fall back to LLM candidate answering using
$\mathsf{Evid}_q$ if the reported hop count is below two. 
For a reported hop count of at least two, we replace the subquestion
list with $q$ as the sole subquestion if it contains fewer than two
entries. In this branch, the LLM answers all subquestions sequentially
and then performs final aggregation.

\subsection{Execution Configuration}

All LLM branches use the same reasoner. Table~\ref{tab:inference_budgets}
collects the candidate, reference question, answering, and generation limits.

\begin{table}[!htbp]
\caption{Inference limits. Counts and token budgets are upper bounds.}
\label{tab:inference_budgets}
\centering
\begin{tabular}{@{}p{0.76\columnwidth}r@{}}
\toprule
\textbf{Item} & \textbf{Limit} \\
\midrule
Exported candidates ($K_{\mathrm{out}}$) & 10 \\
Candidates for routing and reference questions & 5 \\
Facts per path after global reference question deduplication & 3 \\
Selected reference questions ($N_{\mathrm{ref}}$) & 8 \\
Displayed paths ($K_{\mathrm{evid}}$) & 3 \\
Sequential subquestions ($J_{\max}$) & 3 \\
Context tokens & 4096 \\
Generated tokens: non-aggregation call & 512 \\
Generated tokens: aggregation call & 64 \\
\bottomrule
\end{tabular}
\end{table}

\section{Experimental Details}
\label{app:experimental_protocol}

\subsection{Training and Model Selection}
\label{app:training_configuration}

Table~\ref{tab:model_dimensions} summarizes the retriever configurations for WebQSP and CWQ. The alignment projector consists of two linear layers with dimensions $256 \rightarrow 1024 \rightarrow 5120$ and a ReLU activation between them. The retriever configuration uses $\alpha_1 = 0.1$ and $\alpha_2 = 0.1$ on both datasets, and sets $\lambda_p = 0.3$ for WebQSP and $\lambda_p = 0.4$ for CWQ, with a training budget of 40 epochs and random seed 1234. Dataset-specific optimization and regularization hyperparameters (learning-rate decay $\gamma$, neighbor budget $K$, dropout, and weight decay) are also detailed in Table~\ref{tab:model_dimensions}.
\begin{table}[!htbp]
\caption{Numerical hyperparameters for separate retriever training on WebQSP and CWQ.}
\label{tab:model_dimensions}
\centering
\begin{tabular}{@{}lccc@{}}
\toprule
Hyperparameter & Symbol & WebQSP & CWQ \\
\midrule
GNN hidden dimension & $d$ & 256 & 256 \\
LLM representation dimension & $d_{\mathrm{LLM}}$ & 5,120 & 5,120 \\
Alignment projector hidden dimension & $d_{\mathrm{align}}$ & 1,024 & 1,024 \\
Propagation steps & $L$ & 3 & 3 \\
Linear layers in alignment projector & -- & 2 & 2 \\
Path-score weight & $\lambda_p$ & 0.3 & 0.4 \\
Training batch size & $B$ & 20 & 20 \\
Initial learning rate & $\eta_0$ & $1 \times 10^{-5}$ & $5 \times 10^{-6}$ \\
Per-epoch LR decay factor & $\gamma$ & 0.9985 & 0.9955 \\
Neighbor-selection budget & $K$ & 300 & 200 \\
Dropout rate & -- & 0.05 & 0.10 \\
Weight decay & -- & $2 \times 10^{-5}$ & $5 \times 10^{-5}$ \\
\bottomrule
\end{tabular}
\end{table}

For reasoner adaptation, we fine-tune Llama~2-Chat (7B) using Low-Rank Adaptation (LoRA)~\cite{hu2022lora} on combined training instances from WebQSP and CWQ, using their development splits for validation. Each adaptation instance serializes complete triples from up to $K_{\mathrm{out}} = 10$ exported paths in their original KG direction, resolving entity IDs to surface names and removing self-loops and duplicates. Instances without usable path facts or nonempty answer strings are excluded, without requiring the retrieved paths to contain gold answers. We select the checkpoint with the lowest validation completion loss and merge its LoRA weights into the base model. Table~\ref{tab:reasoner_training_configuration} reports the configuration for this adaptation.

\begin{table}[!htbp]
\caption{LoRA adaptation configuration for the Llama~2-Chat (7B) reasoner.}
\label{tab:reasoner_training_configuration}
\centering
\begin{tabular}{@{}p{0.48\linewidth}p{0.46\linewidth}@{}}\toprule
Setting & Value \\\midrule
Target modules & Query and value projections \\
LoRA rank & 32 \\ LoRA alpha & 64 \\
LoRA dropout & 0.05 \\ Maximum epochs & 5 \\
Learning rate & $1\times10^{-4}$ \\
Learning rate schedule & Cosine decay \\ Warmup ratio & 0.03 \\
Maximum sequence length & 1,024 tokens \\ Per-device batch size & 8 \\
Gradient accumulation & 8 steps \\ Validation interval & 500 steps \\
Checkpoint criterion & Validation completion loss \\\bottomrule
\end{tabular}\end{table}

GNN experiments were conducted on a single NVIDIA A40 GPU in a server equipped with 512~GB of system RAM.
The Llama~2-Chat (7B) reasoner was deployed on the same server
for local GPU inference. All local experiments were implemented in PyTorch.

\bibliographystyle{IEEEtran}
\bibliography{references}

\vfill

\end{document}